\documentclass[11pt,a4paper]{article}

\usepackage[T1]{fontenc}
\usepackage[margin=22mm,top=15mm,bottom=19mm]{geometry}
\usepackage{microtype}
\usepackage{graphicx}
\usepackage{capt-of}
\usepackage{xcolor}
\usepackage{tcolorbox}
\tcbuselibrary{breakable}
\usepackage{titlesec}
\usepackage{amsmath,amssymb}
\usepackage{newtxtext}
\usepackage{newtxmath}
\usepackage{array}
\usepackage{booktabs}
\usepackage{enumitem}
\usepackage[numbers,square,sort&compress]{natbib}
\usepackage{hyperref}

\definecolor{AgiBotBlue}{HTML}{37A1CD}
\colorlet{AgiBotInk}{AgiBotBlue!72!black}
\hypersetup{
  colorlinks=true,
  linkcolor=AgiBotInk,
  urlcolor=AgiBotInk,
  citecolor=AgiBotInk
}

\renewcommand{\thesection}{\Roman{section}}
\renewcommand{\thesubsection}{\Alph{subsection}}
\renewcommand{\thesubsubsection}{\arabic{subsubsection}}
\makeatletter
\renewcommand{\p@subsection}{\thesection-}
\renewcommand{\p@subsubsection}{\thesection-\thesubsection.}
\makeatother
\newcommand{\methodref}[1]{\,\mbox{\scriptsize\citep{#1}}}

\titleformat{\section}
  {\Large\rmfamily\bfseries\color{AgiBotInk}}
  {\thesection.}{0.7em}{}
\titleformat{\subsection}
  {\large\rmfamily\bfseries\color{AgiBotInk}}
  {\thesubsection.}{0.62em}{}
\titleformat{\subsubsection}
  {\normalfont\normalsize\bfseries\color{AgiBotInk}}
  {\thesubsubsection)}{0.55em}{}
\titleformat*{\paragraph}
  {\normalfont\normalsize\bfseries\color{AgiBotInk}}
\titlespacing*{\section}{0pt}{17pt plus 3pt minus 2pt}{8pt}
\setlist[enumerate]{leftmargin=2em,itemsep=3pt,topsep=3pt}

\newcommand{\PaperTitle}{%
  NavRelay: Knowing When to Switch Skills in Compositional Navigation}

\newcommand{\PaperAuthors}{%
  Liang Zhou\textsuperscript{1,2}\quad
  Zhihao Ding\textsuperscript{1,3}\quad
  Jinming Li\textsuperscript{1,*}\quad
  Ziyi Meng\textsuperscript{1}\quad
  Cuican Shen\textsuperscript{1}\quad
  Wenkai Zhao\textsuperscript{1}\quad
  He Zeng\textsuperscript{1}\quad
  Minghui Jia\textsuperscript{1}\quad
  Senhong Huang\textsuperscript{1}\quad
  Qiwei Xu\textsuperscript{1,*}\quad
  Houde Liu\textsuperscript{2,*}}
\newcommand{\PaperAffiliations}{%
  \textsuperscript{1}AGIBOT\qquad
  \textsuperscript{2}Tsinghua University\qquad
  \textsuperscript{3}The Hong Kong Polytechnic University\par
  {\small\textsuperscript{*}\,Corresponding authors}}

\newcommand{\PaperAbstract}{%
Despite advances in human following, route navigation,
and object search, reliably composing these skills
remains challenging. The key challenge is not merely
selecting appropriate navigation skills, but determining
when to switch between them and how to preserve task
state across handoffs. Low-level execution feedback
alone cannot establish whether language-specified
completion conditions have been satisfied, potentially
leading to premature or delayed skill transitions.
To address this challenge, we propose \textbf{NavRelay},
an embodied agent framework for compositional navigation
centered on progress-aware coordination and cross-skill
memory, which decouples continuous skill execution from
language-conditioned stage advancement.
Progress-Aware Skill Scheduling (PASS) delegates
interruptible action batches and triggers high-level
progress review at execution boundaries.
Cross-Skill Shared Execution Memory associates historical
observations, executed trajectories, and task progress
to preserve state across handoffs.
A Skill-Conditioned Evidence Protocol (SCEP) checks
the consistency of cited evidence with execution records,
while retaining semantic completion reasoning in the
planner.

\begingroup\interlinepenalty=10000
On a fixed 100-episode subset of OmniNavBench, NavRelay
achieves 61.0\% SR and 23.0\% CSR, outperforming NavGPT-3
by 11.0 and 19.0 percentage points, respectively.
Compared with direct skill composition, NavRelay improves
ordered intermediate subtask completion from 42.38\% to
59.60\%. Compared with NavGPT-3, it increases the
goal-valid stopping ratio from 54.9\% to 92.4\% and the
goal-valid, order-consistent termination rate from 2.0\%
to 19.0\%. Ablations, five additional navigation benchmarks,
and real-world experiments further demonstrate its
effectiveness and practical applicability.\par\endgroup
}

\newcommand{\PaperLinks}{%
}

\newcommand{\PaperFrontMatter}{%
  \begingroup
  \setlength{\parskip}{0pt}%
  \setlength{\abovecaptionskip}{5pt}%
  \noindent
  \IfFileExists{logos/agibot.png}{%
    \raisebox{-0.5\height}{\includegraphics[height=9mm]{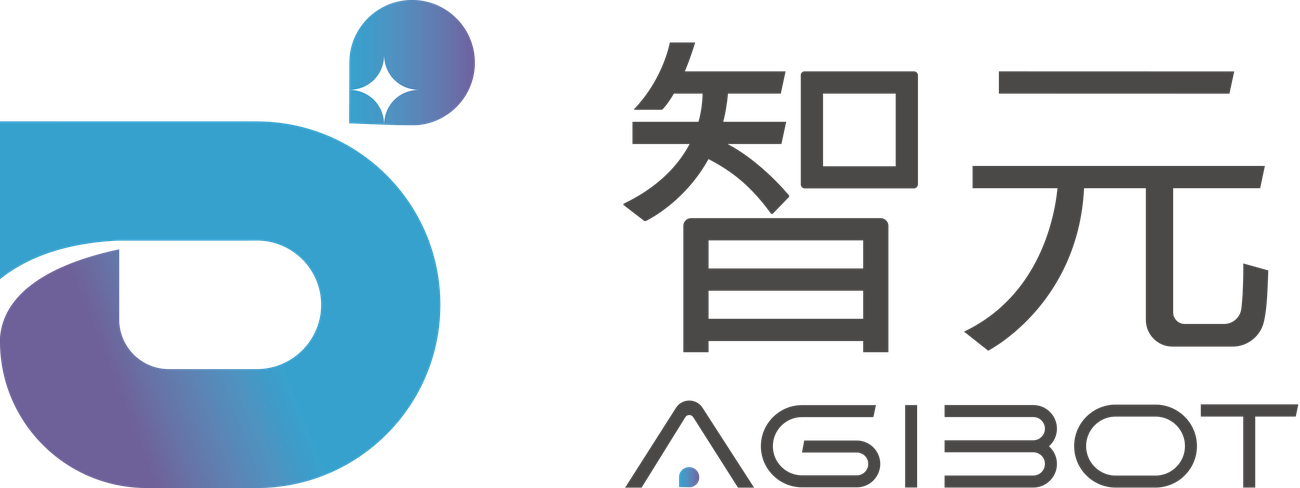}}%
  }{}%
  \hspace{11mm}%
  \IfFileExists{logos/tsinghua.png}{%
    \raisebox{-0.5\height}{\includegraphics[height=11mm]{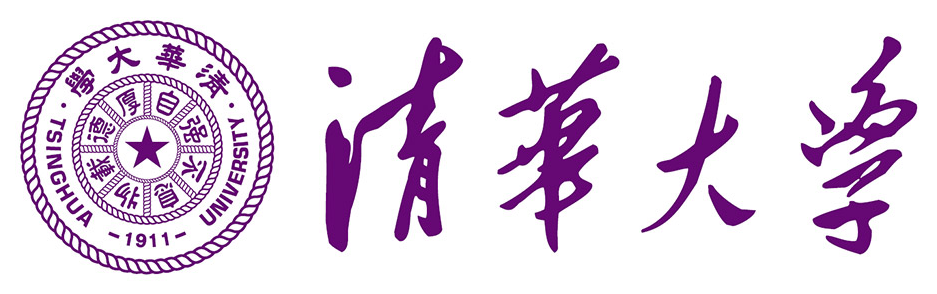}}%
  }{}%
  \hspace{11mm}%
  \IfFileExists{logos/polyu-bilingual.jpg}{%
    \raisebox{-0.5\height}{\includegraphics[trim=36bp 31.92bp 31.2bp 32.4bp,clip,height=11mm]{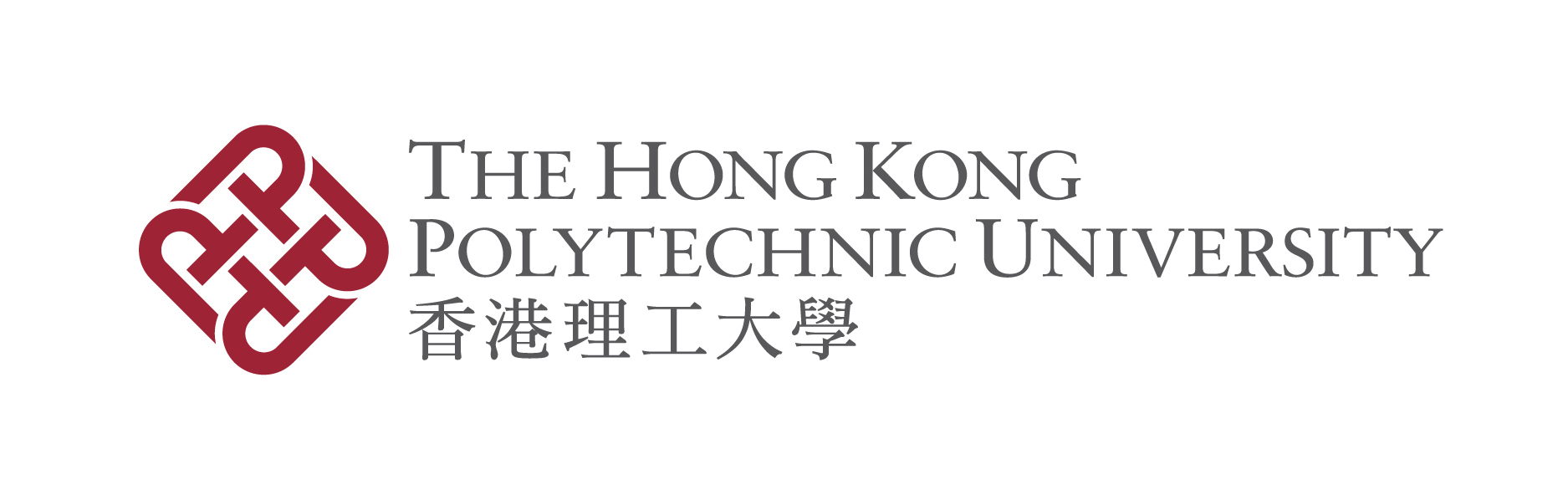}}%
  }{}\par
  \vspace{1.6mm}
  {\color{AgiBotBlue}\rule{\linewidth}{0.9pt}}\par
  \vspace{1.2mm}
  {\centering
    {\rmfamily\bfseries\fontsize{19}{22}\selectfont\PaperTitle\par}
    \vspace{1.2mm}
    {\color{AgiBotBlue!72!white}\rule{\linewidth}{0.35pt}}\par
    \vspace{1.8mm}
    {\rmfamily\bfseries\large\PaperAuthors\par}
    \vspace{1.2mm}
    {\rmfamily\normalsize\PaperAffiliations\par}
  }
  \vspace{3.1mm}
  \noindent\begin{minipage}{\linewidth}
  \centering
  \includegraphics[width=\linewidth]{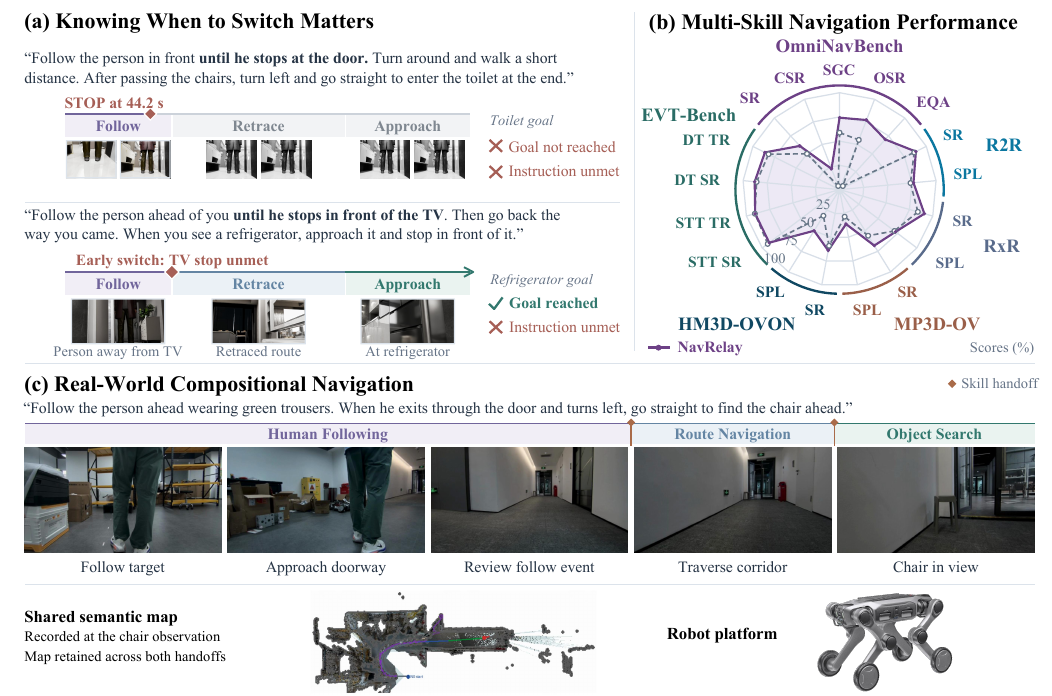}
  {\small \captionof{figure}{\textbf{Why skill switching matters.}
(a) Two failure modes in compositional navigation.
Case 1 terminates before reaching the toilet.
Case 2 reaches the refrigerator but switches skills before
the instructed TV-stop condition is satisfied, illustrating
that goal achievement does not imply compositional completion.
(b) Navigation performance across six benchmarks against
benchmark-specific references.
(c) A physical robot sequentially executes human following,
route navigation, and object search while retaining a
shared spatial map across skill handoffs.}
  \label{fig:motivation}}
  \end{minipage}\par
  \endgroup
  \vspace{1.5mm}
  \begin{tcolorbox}[
    breakable,
    colback=AgiBotBlue!4!white,
    colframe=AgiBotBlue!42!white,
    boxrule=0.55pt,
    arc=2.2mm,
    left=4mm,right=4mm,top=2mm,bottom=2.4mm,
    before skip=2pt
  ]
    {\centering\Large\rmfamily\bfseries\color{AgiBotInk}Abstract\par}
    \medskip
    {\setlength{\parindent}{2em}\linespread{0.94}\selectfont\indent\PaperAbstract\par}
    \PaperLinks
  \end{tcolorbox}
}

\newcommand{\TBD}{\textemdash}

\makeatletter
\newcommand{\PaperTableCaption}[3]{%
  {\centering\normalfont\rmfamily#1%
    \setlength{\parskip}{0pt}%
    \MakeUppercase{#2}\par
    \textsc{#3}\par}%
  \vskip6pt
}
\newcommand{\PaperTableStyle}[1][\fontsize{8}{10}\selectfont]{%
  \centering\normalfont\rmfamily#1%
  \def\@makecaption{\PaperTableCaption{#1}}%
}
\makeatother

\begin{document}
\PaperFrontMatter

\section{Introduction}
\label{sec:introduction}

Recent advances in multimodal large language models (MLLMs) have
enabled embodied navigation agents to combine high-level semantic
reasoning with specialized navigation policies. However, real-world
instructions often require heterogeneous skills to be executed in
sequence. Competence in individual navigation skills does not
guarantee that they can be reliably composed into a coherent task
execution.

Consider a household service instruction: ``Follow the person ahead
into the bedroom, wait until they stop, then return to the living
room and stop beside the houseplant.'' Although the required skill
sequence can be determined beforehand, the appropriate handoff times
depend on actual execution progress. Temporary occlusion may cause
the following controller to report target loss before the instructed
stopping event occurs. Conversely, normal tracking may persist after
the person has stopped. Neither signal alone establishes stage
completion. The robot may therefore reach the houseplant while
violating preceding instruction clauses.
Figure~\ref{fig:motivation}(a) illustrates two related failure modes
in recorded OmniNavBench episodes: termination before reaching the
final goal and goal achievement despite an unmet intermediate
condition. Selecting the next skill and determining when to
switch are thus two distinct decision problems.

Prior work has advanced both navigation skill selection and execution
management for embodied agents. SkillNav \citep{ma2026skillnav}
coordinates specialized navigation skills through instruction
decomposition and dynamic routing. HarnessVLN
\citep{chen2026harnessvln} uses a unified agent harness to manage
execution feedback, memory, and evidence checks. NavHarness
\citep{shi2026navharness} investigates adaptive goal verification
and multimodal history compression, while RoboHarness
\citep{huang2026roboharness} explores memory-driven orchestration
of heterogeneous robot policies. OmniNavBench
\citep{sun2026omninavbench} further brings multiple navigation tasks
into a single episode. Building on these developments, we focus on
task-level handoffs governed by language-specified completion
conditions, where skill transitions depend on observed events and
the execution state accumulated across preceding stages.

This problem presents three interrelated challenges.
\textbf{First, when should task progress be reassessed?}
Skill execution may return due to an interruption or continue after
a required event has occurred, making execution returns and stage
transitions distinct.
\textbf{Second, how should execution history carry over across stages?}
Subsequent skills may require previously visited locations, executed
routes, and historical observations that cannot be recovered from
the current view alone.
\textbf{Third, what evidence should support stage advancement?}
Human following requires temporal observations of target behavior,
route navigation requires linking language clauses to executed
motion sequences, and object search requires observations at the
current pose to assess stopping conditions. Low-level execution
feedback alone cannot establish whether these language-specified
conditions have been satisfied.

To address these challenges, we propose \textbf{NavRelay}, a
progress-aware embodied agent framework for compositional navigation
centered on cross-skill memory coordination.
\textbf{Progress-Aware Skill Scheduling} (PASS) delegates
interruptible action batches and triggers high-level progress review
at execution boundaries or when anomalies occur.
\textbf{Cross-Skill Shared Execution Memory} links time-stamped
visual observations, executed trajectories, route progress, and
visited nodes to preserve task state across skill handoffs.
The \textbf{Skill-Conditioned Evidence Protocol} (SCEP) checks
cited evidence against execution records according to the active
skill. The Planner assesses semantic completion, while the Harness
checks runtime evidence consistency. Together, these mechanisms
decouple continuous skill execution from language-conditioned
stage advancement, integrating progress review, state inheritance,
and completion-request management into a unified execution loop.

We systematically evaluate NavRelay on six navigation
benchmarks and a physical robot platform. On a fixed
100-episode subset of OmniNavBench, NavRelay achieves
61.0\% SR and 23.0\% CSR, outperforming NavGPT-3 by
11.0 and 19.0 percentage points, respectively.
Compared with direct skill composition (NavRelay-Simple),
NavRelay improves ordered intermediate completion from
42.38\% to 59.60\% and all-intermediate completion from
18.92\% to 35.14\%. It further achieves a goal-valid
stopping ratio of 92.4\% and a goal-valid, order-consistent
termination rate of 19.0\%, compared with 54.9\% and
2.0\% for NavGPT-3, respectively. These results highlight
the benefits of progress-aware skill coordination from
ordered intermediate task execution to constraint-aware
final termination. Progressive ablations, individual
navigation benchmarks, and physical robot trials further
assess the proposed mechanisms, individual skill competence,
and practical deployment feasibility.

\textbf{This paper makes three main contributions.}

\begin{enumerate}
    \item We introduce NavRelay and its progress-aware
    skill scheduling mechanism, PASS, which decouples continuous
    skill execution from stage advancement and supports progress
    review, anomaly recovery, and dynamic skill handoffs in
    compositional navigation.

    \item We introduce Cross-Skill Shared Execution Memory
    and SCEP to associate historical observations and
    executed trajectories with task progress and apply
    skill-specific evidence consistency checks, enabling
    cross-stage state inheritance and evidence-conditioned
    completion requests.

    \item We systematically evaluate NavRelay across six
navigation benchmarks and on a physical robot.
Through progressive ablations and stage-wise execution
analysis, we examine the contributions of the proposed
mechanisms and characterize progress-aware compositional
execution from ordered intermediate task completion to
constraint-aware final termination.
\end{enumerate}

\section{Related Work}
\label{sec:related-work}

\subsection{Compositional Navigation and Skill Coordination}

Recent navigation frameworks extend individual capabilities
toward unified and compositional execution.
OmniNav integrates multiple navigation tasks within a unified
architecture \citep{xue2026omninav}, while Uni-LaViRA employs
a shared language--vision--robot-action interface with progress
memory and backtracking \citep{ding2026unilavira}.
SkillNav decomposes instructions into atomic navigation skills
and dynamically routes execution among specialized agents
\citep{ma2026skillnav}.
GOAT-Bench \citep{khanna2024goatbench} and OmniNavBench
\citep{sun2026omninavbench} further evaluate sequential
multimodal goals and heterogeneous navigation tasks,
respectively.
Complementary to skill selection, NavRelay addresses when
an active skill should relinquish control according to
language-specified completion conditions, which need not
coincide with low-level execution returns.

\subsection{Agent Harness and Heterogeneous Skill Orchestration}

AgenticNav exposes navigation capabilities through callable
tools \citep{li2026agenticnav}.
HarnessVLN coordinates planning, execution, and recovery
through structured feedback and evidence-based validation
\citep{chen2026harnessvln}, while NavHarness
\citep{shi2026navharness} introduces adaptive local goals
and goal-specific completion verification.
RoboHarness addresses policy capability boundaries and
state-distribution mismatches during heterogeneous policy
handoffs through execution memory
\citep{huang2026roboharness}.

Complementary to local goal verification and policy-level
handoff mechanisms, NavRelay focuses on task-level
transitions between heterogeneous navigation skills within
a compositional instruction.
It decouples skill execution returns from language-conditioned
stage advancement through interruptible delegation,
semantic progress review, and skill-conditioned runtime
evidence checks.

\subsection{Navigation Memory and Evidence-Grounded Completion}

3D-Mem maintains multiview memory snapshots for spatial
reasoning \citep{yang2025threedmem}.
AgenticNav and HarnessVLN leverage spatial and event-based
execution memory for visual recall, verification, and
recovery \citep{li2026agenticnav,chen2026harnessvln},
while NavHarness \citep{zhao2026navharness} consolidates
navigation experience across successive sessions.

NavRelay emphasizes within-episode state inheritance across
skill boundaries, linking historical observations, executed
trajectories, and spatial records to language-conditioned
task progress.
These records support distinct evidence requirements for
event-based following, sequence-grounded route completion,
and pose-consistent object termination, thereby coupling
shared execution memory with task-level transition decisions.

\section{Method}
\label{sec:method}

\begin{figure}[!htb]
  \centering
  \includegraphics[width=\linewidth]{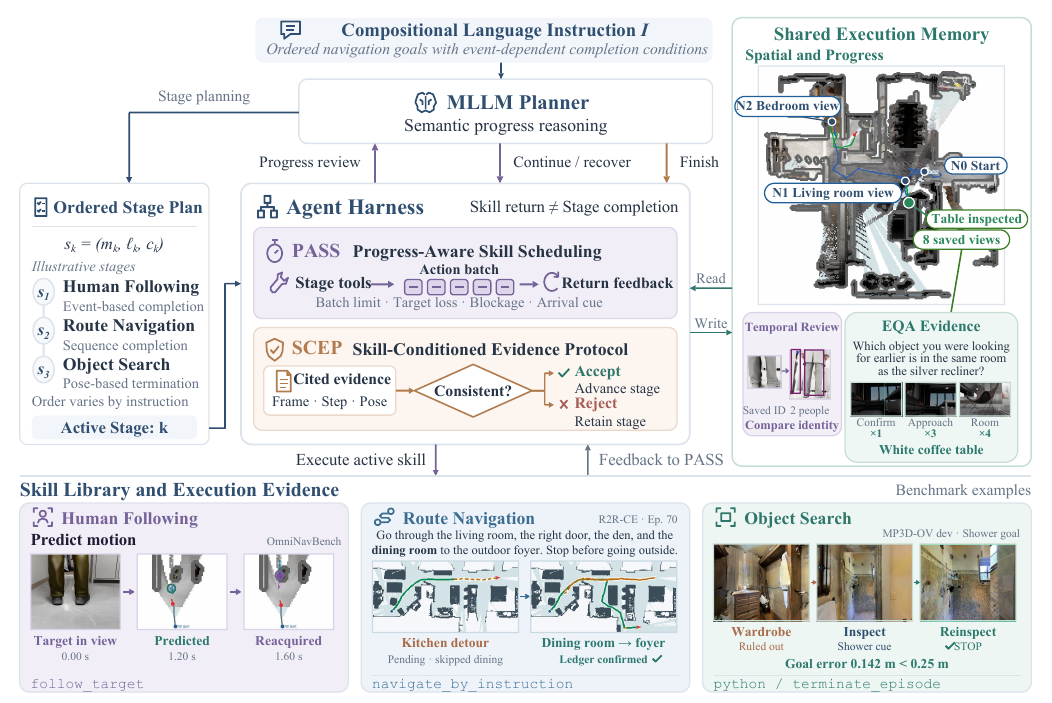}
\caption{\textbf{NavRelay framework and skill-specific enhancements.}
  The Planner assesses semantic completion, PASS delegates
  interruptible skill batches for progress review, and SCEP
  checks cited evidence against execution records before
  stage advancement. Cross-skill shared execution memory
  retains spatial maps, route progress, target identity
  records, and object views for embodied question answering
  (EQA). The skill examples illustrate temporal motion
  prediction and target reacquisition (OmniNavBench),
  trajectory-indexed route recovery (R2R-CE), and
  pose-bound reinspection before \texttt{STOP}
  (MP3D-OV development episode).}
  \label{fig:framework}
\end{figure}

\paragraph{Framework overview.}
As illustrated in Fig.~\ref{fig:framework}, \textbf{NavRelay}
is an embodied agent framework for compositional navigation
centered on progress-aware coordination and cross-skill memory.
Its core design decouples continuous skill execution from
language-conditioned stage advancement.
Given a compositional instruction, the MLLM Planner constructs
an ordered sequence of stages with observable completion
conditions, while the Agent Harness coordinates heterogeneous
navigation skills according to the active stage.

NavRelay integrates three complementary mechanisms.
\textbf{Progress-Aware Skill Scheduling (PASS)} delegates
interruptible action batches and triggers progress review at
execution boundaries or interruptions.
\textbf{Cross-Skill Shared Execution Memory} associates historical
observations, executed trajectories, and task progress to support
completion assessment and cross-stage state inheritance.
The \textbf{Skill-Conditioned Evidence Protocol (SCEP)} checks
cited evidence against execution records according to the active
skill. Upon each execution return, the Planner reviews feedback
and shared memory to decide whether to continue, recover, or
request completion. A nonterminal stage advances only when its
completion request passes the corresponding runtime checks.

\subsection{Progress-Aware Skill Scheduling}
\label{sec:pass}

PASS separates two decisions in compositional navigation:
when to review execution progress and when to advance the
task stage. Skills execute interruptible action batches,
whereas stage advancement depends on the Planner's
assessment of language-specified completion conditions
and the acceptance of a corresponding completion request.

\subsubsection{Stage-wise Task Representation}

A compositional instruction specifies not only an ordered
sequence of skills but also the conditions under which
their execution should end. NavRelay represents these
conditions explicitly through a
\emph{completion-conditioned stage representation}.
Given a natural-language instruction $I$, the MLLM Planner
produces
\begin{equation}
  \mathcal S=f_\theta(I)=(s_1,\ldots,s_K),\qquad
  s_k=(m_k,\ell_k,c_k).
  \label{eq:stage-representation}
\end{equation}
Here, $m_k$, $\ell_k$, and $c_k$ denote the skill type,
local instruction, and observable completion condition
of stage $k$, respectively. For example, following a
person until they stop in the bedroom specifies both
a skill and an event-conditioned handoff.
NavRelay maintains a single active stage index.
The Planner derives the stages from the instruction
without benchmark-provided subtask types, target IDs,
or ground-truth annotations.

\subsubsection{Stage-Conditioned Tool Interface}

NavRelay conditions tool access on the active stage
while preserving access to shared task-management,
observation, and memory capabilities.
For stage $k$, the available tool set is
\begin{equation}
  \mathcal T_k=\mathcal T_{\mathrm{shared}}(k)
  \cup\mathcal T_{m_k},
  \label{eq:tools}
\end{equation}
where $\mathcal T_{\mathrm{shared}}(k)$ denotes the
accessible shared tools and $\mathcal T_{m_k}$ denotes
the skill-specific tools.
Representative tools are summarized in
Table~\ref{tab:skill-tools}.

\begin{table}[!htb]
  \PaperTableStyle[\normalsize]
  \caption{Representative tools in the stage-conditioned interface.}
  \label{tab:skill-tools}
  \setlength{\tabcolsep}{5pt}
  \renewcommand{\arraystretch}{1.15}
  \begin{tabular*}{\linewidth}
    {@{\extracolsep{\fill}}
    >{\raggedright\arraybackslash}p{0.22\linewidth}
    >{\raggedright\arraybackslash}p{0.42\linewidth}
    >{\raggedright\arraybackslash}p{0.28\linewidth}@{}}
    \toprule
    \textbf{Category}
    & \textbf{Representative tools}
    & \textbf{Function}\\
    \midrule
    Task management
    & {\small \texttt{set\_plan},
      \texttt{task\_status},
      \texttt{complete\_subtask}}
    & Stage planning, progress queries, completion requests\\

    Perception and memory
    & {\small \texttt{observe\_forward},
      \texttt{observe\_local\_map},
      \texttt{read\_skill}}
    & Visual observations, memory and skill retrieval\\

    Human following
    & {\small \texttt{remember\_target},
      \texttt{recall\_target},
      \texttt{follow\_target}}
    & Target binding, identity recovery, closed-loop following\\

    Route navigation
    & {\small \texttt{navigate\_by\_instruction},
      \texttt{navigate\_relative}}
    & Route execution and local correction\\

    Object navigation and recovery
    & {\small \texttt{python},
      \texttt{annotate\_node},
      \texttt{navigate\_to\_node},
      \texttt{terminate\_episode}}
    & Programmable search, revisits, and termination\\
    \bottomrule
  \end{tabular*}
\end{table}

Some operations may also be invoked indirectly through
programmable tools. All skills expose a common runtime
interface for execution feedback, actual motion outcomes,
and relevant observations.

\subsubsection{Interruptible Skill Execution}

Language-specified events do not necessarily coincide
with low-level execution boundaries. PASS therefore
adopts \emph{interruptible skill delegation}, allowing
the Planner to reassess task progress at budget limits
or when execution events require intervention.

Let $b_m(t)$ denote the execution budget consumed during
the current delegation of skill $m$, $B_m$ its budget
limit, and $\chi_m$ its interruption condition.
The skill return condition is defined as
\begin{equation}
  R_m(t)=\mathbf 1\!\left[
    b_m(t)\ge B_m\;\lor\;
    \chi_m(\mathcal O_{\leq t},
    \mathcal F_{\leq t})=1
  \right].
  \label{eq:skill-return}
\end{equation}
Here, $\mathcal O_{\leq t}$ and $\mathcal F_{\leq t}$
denote observations and execution feedback accumulated
during the current delegation.
Interruption conditions are skill-dependent:
human following returns upon persistent target loss
or repeated obstruction; route navigation returns at
the waypoint limit, motion blockage, or consecutive
arrival suggestions; and programmable object search
interrupts subsequent actions at review limits or
on errors.

Upon execution return, the Harness records actual
motions and relevant observations in shared execution
memory. The Planner reviews the resulting feedback
and decides whether to continue, recover, or request
stage completion.

\subsubsection{Evidence-Conditioned Stage Transition}

Execution return triggers progress review,
not stage advancement.
Let $t_j$, $\mathbf p_j$, and $k_j$ denote the environment
step, robot pose, and active stage at high-level decision
round $j$, with active skill $m=m_{k_j}$.
The Planner selects operation $a_j$ and cites evidence
$E_j$ when requesting completion.
For a nonterminal stage $k_j<K$, the transition rule is
\begin{equation}
  k_{j+1}=k_j+\mathbf 1\!\left[
    a_j\in\mathcal A_m^{\mathrm{complete}}
    \land V_m(E_j;t_j,\mathbf p_j,\mathcal M_j)=1
  \right],
  \label{eq:stage-transition}
\end{equation}
where $\mathcal A_m^{\mathrm{complete}}$ denotes completion
operations available for skill $m$, $\mathcal M_j$ is
shared execution memory, and $V_m$ is the skill-conditioned
runtime evidence check specified by SCEP.

The Planner assesses the completion condition $c_{k_j}$
using current and historical observations, while $V_m$
checks the cited evidence against execution records.
A rejected completion request retains the active stage.
An accepted request advances the stage, updates the
available tools, and preserves shared execution memory.
The next skill thus continues from the robot's actual
state. At the final stage, \texttt{STOP} is issued only
after the corresponding termination check passes.

\subsection{Cross-Skill Shared Execution Memory}
\label{sec:shared-execution-memory}

Skill handoffs require not only transferring control but also
preserving the execution state accumulated across preceding stages.
NavRelay maintains \emph{Cross-Skill Shared Execution Memory}
throughout an episode to support both stage-completion assessment
and cross-skill continuation. It integrates execution-indexed
progress memory, shared spatial memory, and temporal memory,
linking language instructions, historical observations, and
actual robot motion.

\subsubsection{Execution-Indexed Progress Memory}

Geometric trajectories record where the robot has traveled,
whereas task progress describes which language constraints
have been satisfied. NavRelay connects these representations
by associating instruction clauses and supporting observations
with executed trajectory segments. At environment step $t$,
progress memory is represented as
\begin{equation}
  \mathcal M_t^{\mathrm{prog}}=(P_t,N_t,L_t),\qquad
  P_t=(\mathbf r_0,\ldots,\mathbf r_n),
  \label{eq:progress-memory}
\end{equation}
where $P_t$ is the executed trajectory, $N_t$ the set of
named visit nodes, and $L_t$ the Route Ledger.
Each node $\nu$ stores its trajectory index $i_\nu$,
while each translation edge
$e_i=(\mathbf r_{i-1},\mathbf r_i)$ records its execution
step and stage.

The Planner associates language clauses with traversed
trajectory intervals using observations and motion feedback.
Let $\mathcal E_k[t_a,t_b]$ denote the translation edges
executed by stage $k$ within the specified step interval.
Node retrieval and ledger updates follow
\begin{equation}
  \begin{aligned}
    \operatorname{loc}(\nu)&=\mathbf r_{i_\nu},\\
    L_t(e_i)&\leftarrow(q,\ell,t_{\mathrm{ev}},\eta),
    \quad e_i\in\mathcal E_k[t_a,t_b].
  \end{aligned}
  \label{eq:route-ledger}
\end{equation}
Here, $\ell$ denotes the instruction clause, $q$ the
Planner-assigned status (\texttt{confirmed} or
\texttt{pending}), and $t_{\mathrm{ev}}$ and $\eta$
the supporting observation step and description.
The Harness checks stage boundaries, evidence provenance,
and correspondence with actual translation edges before
accepting ledger updates. The Planner may revise these
records as new observations arrive.

The ledger and named nodes persist across skill handoffs,
allowing subsequent skills to query unresolved clauses and
retrieve historical locations as executable navigation targets.
Progress memory thus preserves both task progress and its
execution context.

\subsubsection{Shared Spatial Memory}

NavRelay maintains a shared spatial representation to make
observations acquired by one skill accessible to subsequent
skills. RGB-D observations are projected into a common grid
map anchored at the episode's starting position.
Let $D_t(u,v)$ denote optical-axis depth, $K_{\mathrm{cam}}$
the camera intrinsics, $(R_t,\mathbf c_t)$ the
camera-to-navigation-frame transformation, and $\mathbf o_0$
the starting position. The projection is
\begin{equation}
  \begin{aligned}
    \mathbf x_t(u,v)
      &=R_t\!\left(D_t(u,v)K_{\mathrm{cam}}^{-1}
      \tilde{\mathbf u}\right)+\mathbf c_t-\mathbf o_0,\\
    g_t(u,v)
      &=\left\lfloor
      \frac{\Pi_{\mathrm h}\mathbf x_t(u,v)}{\delta}
      \right\rfloor,
  \end{aligned}
  \label{eq:rgbd-projection}
\end{equation}
where $\tilde{\mathbf u}=(u,v,1)^\top$, $\Pi_{\mathrm h}$
extracts the horizontal coordinates, and $\delta$ denotes
the grid resolution. In simulation, $\delta=0.05\,\mathrm m$,
with robot poses provided by Isaac Sim at runtime.
The map incrementally accumulates traversability, static
occupancy evidence, and visual appearance cues.

On this shared spatial reference, the Planner associates
task-relevant landmarks with named nodes, semantic
descriptions, and historical viewpoints using the trajectory
indices in Eq.~\eqref{eq:route-ledger}.
Subsequent skills reuse these records for spatial reasoning,
revisiting, and memory-guided exploration, while current
observations support target assessment upon arrival.

\subsubsection{Temporal Memory for Dynamic Targets}

Unlike static landmarks, moving targets require
time-dependent memory. NavRelay retains target identity
references, reliable position observations, and time-stamped
visual frames for short-term tracking recovery and
retrospective event assessment.

During following, the system stores an initial appearance
reference and reliable observations $(s_i,\mathbf h_i)$,
where $s_i$ is simulation time and $\mathbf h_i$ is the
target's horizontal position.
Given a recent sample set $\mathcal I$, target velocity
and position are estimated as
\begin{equation}
  \begin{aligned}
    \mathbf v_{\mathrm{fit}}
      &=\frac{\sum_{i\in\mathcal I}(s_i-\bar s)\mathbf h_i}
      {\sum_{i\in\mathcal I}(s_i-\bar s)^2},\\
    \widehat{\mathbf h}_t
      &=\operatorname{clip}_{B_t}\!\left(
      \mathbf h_\ast,\,
      \mathbf h_\ast+(s_t-s_\ast)\mathbf v\right).
  \end{aligned}
  \label{eq:dynamic-target}
\end{equation}
Here, $\bar s$ is the mean sample time,
$(s_\ast,\mathbf h_\ast)$ is the latest reliable
observation, $\mathbf v$ is the constrained fitted velocity,
and $\operatorname{clip}_{B_t}$ denotes occupancy-aware
truncation of the predicted motion.
Predictions remain valid for a limited time interval.

Temporal memory distinguishes motion predictions from
historical event evidence. Predictions guide target
reacquisition during short occlusions, whereas time-stamped
review frames allow the Planner to assess previously
observed language-specified events and cite them in completion
requests. Together, the three memory representations support
progress assessment, execution recovery, and state
inheritance across heterogeneous navigation skills.

\subsection{Skill-Conditioned Evidence Protocol}
\label{sec:scep}

NavRelay introduces a \emph{Skill-Conditioned Evidence
Protocol (SCEP)} that couples semantic completion
verification with runtime evidence validation.
As illustrated in Fig.~\ref{fig:framework}, heterogeneous
skills require distinct evidence for completion:
temporal target events for following, ordered execution
records for route navigation, and current-pose observations
for object termination.

To specify the evidence interface for $V_m$ in
Eq.~\eqref{eq:stage-transition}, a completion request
at stage $k$ is represented as
\begin{equation}
  \mathcal D_k=(m_k,\mathcal O_k^{e},
  \mathcal P_k^{e},\mathcal Q_k^{e}),
  \label{eq:evidence-interface}
\end{equation}
where $\mathcal O_k^{e}$ denotes observations,
$\mathcal P_k^{e}$ associated poses and execution records,
and $\mathcal Q_k^{e}$ semantic explanations and evidence
references. The Planner verifies the language-specified
completion condition $c_k$, while the Harness validates
the cited evidence against actual execution records.
Stage advancement requires a positive semantic assessment
and successful runtime validation.

\subsubsection{Temporally Grounded Human Following}

Following completion depends on instructed target events
rather than tracking status alone.
Using the temporal memory in
Section~\ref{sec:shared-execution-memory}, the Planner
verifies target identity, instructed behavior, and
associated spatial conditions from current and historical
observations. Motion prediction supports reacquisition
but does not constitute event evidence.

A completion request includes the current step
$t_{\mathrm{req}}$, evidence description $\eta$,
and optional review-frame steps $H_k$:
\begin{equation}
  \begin{aligned}
    V_{\mathrm{follow}}={}&[t_{\mathrm{req}}=t]
      \land[a_k=1]\\
      &\land[n_k>0]\land[\eta\neq\varnothing]\\
      &\land C_{\mathrm{hist}}(H_k),
  \end{aligned}
  \label{eq:follow-check}
\end{equation}
where $t$ is the current environment step, $a_k$ indicates
visual target binding, and $n_k$ counts following-control
steps with valid target observations.
$C_{\mathrm{hist}}$ requires two to six strictly increasing
review-frame steps from the active stage if $H_k$ is
supplied; otherwise, the stored identity must be
\texttt{confirmed}.
These constraints ground event verification in recorded
following execution.

\subsubsection{Sequence-Grounded Route Navigation}

Route completion requires satisfying ordered language
constraints beyond endpoint achievement.
The Route Ledger in Eq.~\eqref{eq:route-ledger}
associates route clauses with executed trajectory segments.

Let $t_k^0$ denote the stage starting step,
$[t_a,t_b]$ the cited execution interval,
$t_{\mathrm{ev}}$ the supporting observation step,
and $\mathcal O_t$ the recorded observation steps.
Ledger updates are validated by
\begin{equation}
  \begin{aligned}
    V_{\mathrm{ledger}}={}&[t_k^0\le t_a\le t_b\le t]\\
      &\land[t_{\mathrm{ev}}\in\mathcal O_t]\\
      &\land[\mathcal E_k[t_a,t_b]\neq\varnothing],
  \end{aligned}
  \label{eq:ledger-check}
\end{equation}
where $\mathcal E_k[t_a,t_b]$ denotes actual translation
edges within the specified interval.

Using the ledger and associated observations, the Planner
verifies route-clause satisfaction, landmark order,
directional actions, and endpoint relations independently
of the VLA's arrival suggestions.
Unresolved clauses guide local correction and retracing.
Completion requests undergo separate runtime checks
of the current step and nonempty evidence description.

\subsubsection{Pose-Consistent Object Termination}

NavRelay introduces \emph{Pose-Bound Goal Verification}
to distinguish memory-guided exploration from current-pose
termination. Through an \emph{Inspect--Stop} protocol,
the Planner verifies the target category, proximity,
and instructed spatial relations using a fresh observation
before submitting an object box and category evidence.

Let $(\bar i,\bar t,\bar{\mathbf p})$ denote the confirmation
frame identifier, environment step, and robot pose,
including position and yaw.
Given frame ID $i$, box $b$, and category evidence
$e_{\mathrm{cat}}$, the runtime check is
\begin{equation}
  \begin{aligned}
    V_{\mathrm{stop}}={}&[(i,t,\mathbf p_t)
      =(\bar i,\bar t,\bar{\mathbf p})]\\
      &\land\operatorname{ValidBox}(b)\\
      &\land[|\operatorname{trim}(e_{\mathrm{cat}})|>0].
  \end{aligned}
  \label{eq:stop-check}
\end{equation}
Here, $\operatorname{ValidBox}(b)$ requires a positive-area
box with normalized coordinates in $[0,1000]$.
Subsequent motion or a change in the environment step
invalidates the confirmation and requires reinspection.
\texttt{STOP} is issued following positive semantic
assessment and successful runtime validation.

SCEP thus couples skill-specific semantic verification
with execution-grounded evidence constraints, supporting
language-conditioned stage advancement and termination
without treating skill returns as completion signals.

\section{Experiments}
\label{sec:experiments}

\subsection{Experimental Setup}
\label{sec:experimental-setup}

\paragraph{Benchmarks and Evaluation Protocol.}
We evaluate NavRelay on six navigation benchmarks to assess
compositional execution and individual skill competence.
OmniNavBench \citep{sun2026omninavbench} serves as our primary
benchmark for heterogeneous skill coordination within a single
episode, using GRScenes environments and the Aliengo quadruped
in Isaac Sim. R2R-CE \citep{anderson2018r2r,krantz2020vlnce} and
RxR-CE \citep{ku2020rxr,krantz2020vlnce} evaluate instruction following,
MP3D-OV \citep{liu2026stopwatch} and HM3D-OVON \citep{yokoyama2024hm3dovon} evaluate open-vocabulary object navigation,
and EVT-Bench \citep{wang2025trackvla} evaluates dynamic target following.

To ensure reproducible comparisons, we use fixed
evaluation subsets across all benchmarks.
For OmniNavBench, we select 100 episodes using the
fixed sampling key \texttt{o11-grscenes-aliengo-100-v1}.
For R2R-CE, we reuse Open-Nav's released 100-episode
\texttt{val\_unseen} subset \citep{qiao2025opennav}.
For RxR-CE, we sample 100 English guide episodes
from \texttt{val\_unseen} using seed 20261126.
For MP3D-OV, we use a scene-stratified subset of
100 validation episodes with seed 42.
For HM3D-OVON, we reuse Uni-LaViRA's published
100-episode subset \citep{ding2026unilavira}.
For EVT-Bench, we use 100 validation episodes per
tracking setting, with seed 20260910 for STT sampling
and DT subset extension.
All directly reproduced baselines use matched episode
IDs, environment configurations, and evaluation protocols.

\paragraph{Evaluation Metrics.}
Following the official OmniNavBench evaluation code,
SR measures successful termination within the final
goal region, while CSR measures ordered completion of
all subtasks, independently of the final \texttt{STOP}
criterion. We also report Sub-Goal Completion (SGC),
Oracle Success Rate (OSR), Success weighted by Path
Length (SPL), and embodied question-answering accuracy
(EQA). Stage-wise analysis further examines ordered
intermediate completion and final-stage termination.
For R2R-CE, we report NE, SR, SPL, and OSR; for
RxR-CE, SR, SPL, and nDTW; and for object navigation,
SR and SPL. For EVT-Bench, we report SR, Tracking
Rate (TR), and Collision Rate (CR) under STT and DT.

\paragraph{Implementation Details.}
NavRelay employs GPT-6 Astra \citep{dai2026astra} as the high-level MLLM
Planner and NavGPT3-8B \citep{zhou2026navgpt3} as the underlying navigation
model for both human following and route navigation.
Object search is performed through programmable tools
that integrate visual observations, motion execution,
and shared memory retrieval.
The shared RGB-D map uses a grid resolution of
$0.05\,\mathrm{m}$ in simulation.
Progressive ablations retain the same Planner,
underlying navigation models, task instances, and
execution budget while sequentially introducing
optimized navigation tools (Tools), cross-skill shared
execution memory (Memory), PASS, and SCEP.

\subsection{Main Results on OmniNavBench}
\label{sec:omninav-main}

OmniNavBench serves as our primary benchmark for
evaluating compositional navigation, where robots must
satisfy intermediate language constraints in addition
to reaching the final goal. We compare NavRelay with
direct skill composition (NavRelay-Simple), the
agent-based NavGPT-3, and unified navigation models
OmniNav and Uni-NaVid. We evaluate NavGPT-3 on our
fixed OmniNavBench subset.

As shown in Table~\ref{tab:omninav-main}, NavRelay
achieves 61.0\% SR and 23.0\% CSR, obtaining the highest
reported values in five of the six metrics.
Compared with NavGPT-3, NavRelay improves SR and CSR
by 11.0 and 19.0 percentage points, respectively,
while increasing SGC from 58.74 to 74.20.
Notably, NavGPT-3 achieves higher SR but lower CSR
than NavRelay-Simple, illustrating that endpoint
achievement does not necessarily translate into
better compositional execution.

NavRelay improves both SR and CSR over NavRelay-Simple
by 26.0 and 11.0 percentage points, respectively,
highlighting the benefits of coordinated execution
over direct skill composition. Compared with OmniNav,
these improvements reach 57.0 and 16.0 percentage
points, respectively. Its SPL remains below those of
NavGPT-3 and NavRelay-Simple.
Subsequent ablations and stage-wise execution analysis further
examine mechanism contributions and execution behavior.

\begin{table}[!htb]
  \PaperTableStyle[\normalsize]
  \caption{Compositional navigation performance on a fixed
100-episode subset of OmniNavBench.}
  \label{tab:omninav-main}
  \begin{tabular*}{\linewidth}
  {@{\extracolsep{\fill}}lcccccc@{}}
    \toprule
    \textbf{Method}
      & \textbf{SR}$\uparrow$
      & \textbf{CSR}$\uparrow$
      & \textbf{SGC}$\uparrow$
      & \textbf{OSR}$\uparrow$
      & \textbf{SPL}$\uparrow$
      & \textbf{EQA}$\uparrow$\\
    \midrule
    Uni-NaVid\methodref{zhang2025uninavid}
      & 1.00 & 5.00 & 56.06 & 23.00
      & 0.21 & 0.00\\
    OmniNav\methodref{xue2026omninav}
      & 4.00 & 7.00 & 56.56 & 20.00
      & 1.41 & \TBD\\
    NavRelay-Simple
      & 35.00 & 12.00 & 62.53 & 50.00
      & 9.10 & 0.00\\
    NavGPT-3\methodref{zhou2026navgpt3}
      & 50.00 & 4.00 & 58.74 & 55.00
      & \textbf{10.01} & 5.00\\
    \midrule
    \textbf{NavRelay}
      & \textbf{61.00}
      & \textbf{23.00}
      & \textbf{74.20}
      & \textbf{77.00}
      & 7.86
      & \textbf{70.00}\\
    \bottomrule
  \end{tabular*}
\end{table}

\subsection{Progressive Ablation}
\label{sec:ablation}

To assess the contributions of the proposed mechanisms,
we progressively introduce optimized navigation tools
(Tools), cross-skill shared execution memory (Memory),
PASS, and SCEP under the same evaluation protocol.

As shown in Table~\ref{tab:omninavbench-cumulative-ablation},
optimized tools improve ordered intermediate completion
from 25.50\% to 42.38\%, while shared execution memory
yields the largest incremental SR gain, from 35.0\% to
49.0\%. Incorporating PASS further improves SR to 57.0\%
and ordered intermediate completion to 51.99\%.
Introducing SCEP increases CSR from 14.0\% to 23.0\%
and all-intermediate completion from 21.62\% to 35.14\%.
Overall, NavRelay improves ordered intermediate completion
from 25.50\% to 59.60\%, highlighting the complementary
roles of cross-skill state inheritance, progress-aware
scheduling, and evidence-conditioned stage advancement
in compositional navigation.

\begin{table*}[t]
  \PaperTableStyle[\small]
  \caption{Cumulative ablation on the fixed 100-episode OmniNavBench subset.}
  \label{tab:omninavbench-cumulative-ablation}
  \centering
  \setlength{\tabcolsep}{5pt}
  \renewcommand{\arraystretch}{1.10}
  \begin{tabular*}{\linewidth}{@{\extracolsep{\fill}}lcccc@{}}
    \toprule
    \textbf{Configuration}
      & \textbf{SR} $\uparrow$
      & \textbf{CSR} $\uparrow$
      & \textbf{Ordered Intermediate} $\uparrow$
      & \textbf{All-Intermediate} $\uparrow$ \\
    \midrule
    Baseline
      & 38.00\% & 5.00\%  & 77/302 (25.50\%)  & 4/74 (5.41\%) \\
    + Tools
      & 35.00\% & 12.00\% & 128/302 (42.38\%) & 14/74 (18.92\%) \\
    + Memory
      & 49.00\% & 13.00\% & 145/302 (48.01\%) & 15/74 (20.27\%) \\
    + PASS
      & 57.00\% & 14.00\% & 157/302 (51.99\%) & 16/74 (21.62\%) \\
    + SCEP (NavRelay)
      & \textbf{61.00\%} & \textbf{23.00\%}
      & \textbf{180/302 (59.60\%)} & \textbf{26/74 (35.14\%)} \\
    \bottomrule
  \end{tabular*}
\end{table*}

\subsection{Stage-Wise Execution Analysis}
\label{sec:stage-wise-analysis}

Knowing when to switch skills is essential for preserving
ordered task progress in compositional navigation.
NavRelay conditions skill handoffs on language-specified
completion conditions and actual execution progress.
To assess the effectiveness of this design, we analyze
intermediate task completion and final-stage termination
on the same 100 OmniNavBench episodes.

\paragraph{Ordered Intermediate Task Completion.}
\label{sec:intermediate-completion}
Using recorded trajectories, we measure the proportion of
302 geometrically referenced nonterminal subtasks reached
in the annotated order, and the proportion of 74 episodes
with complete intermediate geometric references in which
all nonterminal subtasks are reached in order.
CSR evaluates the full ordered instruction, including
the final subtask, across all 100 episodes.

As shown in Table~\ref{tab:intermediate-task-completion},
NavRelay achieves the highest ordered intermediate
completion rate (59.60\%) and all-intermediate completion
rate (35.14\%). Compared with direct skill composition
(NavRelay-Simple), NavRelay reaches 52 additional
intermediate subtasks in order and completes the
intermediate sequence in 12 additional episodes,
improving the respective rates by 17.22 and 16.22
percentage points. Together with the CSR improvement
from 12.0\% to 23.0\%, these results highlight the
benefits of completion-conditioned skill handoffs
in preserving ordered task progress.

\begin{table}[!htb]
  \PaperTableStyle[\normalsize]
  \caption{Ordered intermediate task completion and
  compositional success on the fixed 100-episode
  OmniNavBench subset.}
  \label{tab:intermediate-task-completion}
  \setlength{\tabcolsep}{4pt}
  \renewcommand{\arraystretch}{1.08}
  \begin{tabular*}{\linewidth}
    {@{\extracolsep{\fill}}lccc@{}}
    \toprule
    \textbf{Method}
      & \shortstack{Ordered intermediate\\subtasks (302)}
      & \shortstack{All intermediate\\subtasks (74 episodes)}
      & \shortstack{CSR\\(100 episodes)} \\
    \midrule
    OmniNav\methodref{xue2026omninav}
      & 97/302 (32.12\%)
      & 10/74 (13.51\%)
      & 7/100 (7\%) \\
    Uni-NaVid\methodref{zhang2025uninavid}
      & 100/302 (33.11\%)
      & 7/74 (9.46\%)
      & 5/100 (5\%) \\
    NavGPT-3\methodref{zhou2026navgpt3}
      & 99/302 (32.78\%)
      & 3/74 (4.05\%)
      & 4/100 (4\%) \\
    NavRelay-Simple
      & 128/302 (42.38\%)
      & 14/74 (18.92\%)
      & 12/100 (12\%) \\
    \midrule
    \textbf{NavRelay}
      & \textbf{180/302 (59.60\%)}
      & \textbf{26/74 (35.14\%)}
      & \textbf{23/100 (23\%)} \\
    \bottomrule
  \end{tabular*}
\end{table}

\paragraph{Final-Stage Termination.}
\label{sec:terminal-timing}
We further evaluate final-stage completion decisions
through goal-valid stopping, instruction-order consistency,
and timeliness. The goal-valid stopping ratio is computed
over episodes with a logged \texttt{STOP}, whereas the
goal-valid, order-consistent termination rate is computed
over all 100 evaluation episodes.
For retrospective analysis, timely termination requires
a goal-valid \texttt{STOP} within 5\,s of the first
eligible entry into the 2\,m goal region in simulation
time. Entry times are interpolated from recorded
trajectories under the OSR eligibility rule, including
departure and re-entry when required.

As shown in Table~\ref{tab:four-model-terminal-timing},
NavRelay achieves a goal-valid stopping ratio of 92.4\%,
surpassing NavGPT-3 by 37.5 percentage points.
It further achieves 19 goal-valid, order-consistent
terminations, compared with two for NavGPT-3.
Under the additional timing constraint, NavRelay achieves
six terminations satisfying all three criteria, whereas
none of the compared baselines does.

\begin{table}[!htb]
  \PaperTableStyle[\normalsize]
  \caption{Final-stage termination under goal validity,
  instruction-order consistency, and timing criteria
  on 100 shared OmniNavBench episodes.}
  \label{tab:four-model-terminal-timing}
  \setlength{\tabcolsep}{4pt}
  \renewcommand{\arraystretch}{1.08}
  \begin{tabular*}{\linewidth}
    {@{\extracolsep{\fill}}lrrrrr@{}}
    \toprule
    \textbf{Method}
      & \shortstack{Logged\\STOP}
      & \shortstack{Goal-valid\\STOP}
      & \shortstack{Valid /\\logged}
      & \shortstack{Valid +\\ordered}
      & \shortstack{Valid + ordered\\+ timely} \\
    \midrule
    OmniNav\methodref{xue2026omninav}
      & 25 & 4 & 16.0\% & 0 & 0 \\
    Uni-NaVid\methodref{zhang2025uninavid}
      & 6 & 1 & 16.7\% & 0 & 0 \\
    NavGPT-3\methodref{zhou2026navgpt3}
      & 91 & 50 & 54.9\% & 2 & 0 \\
    \midrule
    \textbf{NavRelay}
      & 66 & \textbf{61} & \textbf{92.4\%}
      & \textbf{19} & \textbf{6} \\
    \bottomrule
  \end{tabular*}
\end{table}

Together, these results support our central design
principle: grounding skill handoffs in execution
progress and language-specified completion conditions
promotes ordered intermediate task execution and
constraint-aware final termination.

\subsection{Performance on Individual Navigation Benchmarks}
\label{sec:individual-benchmarks}

Effective compositional navigation requires both reliable
skill coordination and competent individual skills.
We further evaluate NavRelay on five benchmarks:
R2R and RxR for instruction following, MP3D-OV and
HM3D-OVON for open-vocabulary object navigation, and
EVT-Bench for dynamic target following. These evaluations
complement OmniNavBench by assessing the execution
capabilities of individual skills within the unified
NavRelay framework.

\subsubsection{Instruction Following on R2R and RxR}

We evaluate NavRelay on R2R and RxR to assess
long-horizon instruction following. Interruptible VLA
delegation and trajectory-indexed progress memory
support route progress tracking and recovery from
execution deviations.

As shown in Table~\ref{tab:r2r}, NavRelay achieves
the lowest NE (1.38\,m), highest SR (88.0\%) and
SPL (76.61\%), and a tied-highest OSR (91.0\%)
on R2R among the compared methods. On RxR, NavRelay achieves the highest reported SR (91.0\%).
MIP achieves the highest SPL (72.72\%) and nDTW (81.02\%).
NavRelay achieves 72.34\% SPL and 78.56\% nDTW.
Relative to NavGPT-3, NavRelay improves SR by
2.0 and 10.0 percentage points on R2R and RxR,
respectively, while increasing RxR nDTW by
3.69 percentage points. These results demonstrate
competitive instruction-following performance in
goal achievement, path efficiency, and reference-path
fidelity.

\begin{table}[!htb]
  \PaperTableStyle[\normalsize]
  \caption{Long-horizon instruction-following performance
on R2R and RxR.}
  \label{tab:r2r}
  \footnotesize
  \setlength{\tabcolsep}{2.5pt}
  \begin{minipage}[t]{0.495\linewidth}
    \centering
    \textbf{(a) R2R} (Open-Nav-100)\par\smallskip
    \begin{tabular*}{\linewidth}
      {@{\extracolsep{\fill}}lrrrr@{}}
      \toprule
      \textbf{Method}
        & \textbf{NE}$\downarrow$
        & \textbf{SR}$\uparrow$
        & \textbf{SPL}$\uparrow$
        & \textbf{OSR}$\uparrow$\\
      \midrule
      Open-Nav\methodref{qiao2025opennav} & 6.70 & 19 & 16.1 & 23.0\\
      SmartWay\methodref{shi2025smartway} & 7.01 & 29 & 22.5 & 51.0\\
      Three-Step Nav\methodref{zheng2026threestep} & 5.87 & 34 & 29.1 & 39.0\\
      STRIDER\methodref{he2025strider} & 6.91 & 35 & 30.3 & 39.0\\
      LaViRA\methodref{ding2026lavira} & 6.54 & 38.3 & 28.3 & 48.7\\
      EvoNav\methodref{dai2026evonav} & 5.04 & 43 & 37.8 & 51.0\\
      MIP (record 2)\methodref{zhou2026mip} & \TBD & 75 & \TBD & \TBD\\
      GPT-6 Astra\methodref{dai2026astra}  & 3.00 & 75.7 & 65.6 & 80.7\\
      WorldSketch\methodref{wang2026worldsketch} & 2.86 & 75.7 & 57.5 & 83.0\\
      AgenticNav\methodref{li2026agenticnav} & 3.48 & 76 & 66.5 & 78.0\\
      MIP (record 1)\methodref{zhou2026mip} & 2.70 & 83 & 71.3 & 86.7\\
      NavGPT-3\methodref{zhou2026navgpt3} & 1.73 & 86 & 73.49 & \textbf{91}\\
      \midrule
      \textbf{NavRelay}
        & \textbf{1.38} & \textbf{88} & \textbf{76.61} & \textbf{91}\\
      \bottomrule
    \end{tabular*}
  \end{minipage}\hfill%
  \begin{minipage}[t]{0.475\linewidth}
    \centering
    \textbf{(b) RxR} (random 100-episode subsets)\par\smallskip
    \begin{tabular*}{\linewidth}{@{\extracolsep{\fill}}lrrr@{}}
      \toprule
      \textbf{Method} & \textbf{SR}$\uparrow$ & \textbf{SPL}$\uparrow$
        & \textbf{nDTW}$\uparrow$\\
      \midrule
      Three-Step Nav\methodref{zheng2026threestep} & 35.00 & 26.14 & 51.03\\
      HarnessVLN\methodref{chen2026harnessvln} & 64.00 & 40.39 & 57.97\\
      Uni-LaViRA\methodref{ding2026unilavira} & 65.00 & 41.44 & 58.90\\
      {RecurNav}\textsuperscript{$\dagger$}\methodref{wang2026recurnav} & 67.0 & 55.70 & 70.34\\
      OmniNav\methodref{xue2026omninav} & 73.00 & 61.97 & 68.62\\
      {Codex CLI}\textsuperscript{$\dagger$}\methodref{shi2026navharness} & 76.3 & 60.0 & 71.9\\
      {EmbodiedBrain}\textsuperscript{$\dagger$}\methodref{du2026embodiedbrain} & 81.0 & 62.8 & 77.4\\
      NavGPT-3\methodref{zhou2026navgpt3}  & 81.0 & 68.1 & 74.87\\
      RoboRSI\textsuperscript{$\dagger$}\methodref{sensenova2026roborsi} & 82.0 & 65.61 & 77.85\\
      NavHarness\textsuperscript{$\dagger$}\methodref{shi2026navharness} & 82.5 & 64.7 & 73.8\\
      RetroNav\textsuperscript{$\dagger$}\methodref{tu2026retronav} & 84.0 & 70.9 & \TBD\\
      MIP\methodref{zhou2026mip} & 89.00 & \textbf{72.72} & \textbf{81.02}\\

      \midrule
      \textbf{NavRelay}
       & \textbf{91.0} & 72.34 & 78.56\\
      \bottomrule
    \end{tabular*}
  \end{minipage}
  \par\smallskip
  {\scriptsize\raggedright
  All methods are evaluated on randomly sampled
100-episode subsets, with results averaged over
multiple runs where applicable.
$^{\dagger}$ denotes results on subsets sampled in
the original studies; unmarked methods share the
same fixed subset within each benchmark.}
\end{table}

\subsubsection{Open-Vocabulary Object Navigation on
MP3D-OV and HM3D-OVON}

We evaluate NavRelay on MP3D-OV and HM3D-OVON to
assess open-vocabulary object navigation in unseen
environments. Shared spatial memory supports
memory-guided exploration and revisiting, while the
pose-consistent Inspect--Stop protocol binds termination
requests to current visual observations.

As shown in Table~\ref{tab:mp3d-ov}, NavRelay achieves
the highest reported SR and SPL on both benchmarks.
On MP3D-OV, NavRelay achieves 68.0\% SR and 36.23\%
SPL, surpassing StopWatch by 12.0 and 7.76 percentage
points, respectively. On HM3D-OVON, NavRelay achieves
64.0\% SR and 50.01\% SPL, outperforming Uni-LaViRA
by 4.0 and 9.51 percentage points, respectively.
These results demonstrate improvements in both goal
achievement and success-weighted path efficiency
across the two benchmarks.

\begin{table}[!htb]
  \PaperTableStyle[\normalsize]
  \caption{Open-vocabulary object navigation performance
on MP3D-OV and HM3D-OVON.}
  \label{tab:mp3d-ov}
  \begin{minipage}[t]{0.48\linewidth}
    \centering
    \textbf{(a) MP3D-OV} (scene-stratified 100)\par\smallskip
    \begin{tabular*}{\linewidth}
      {@{\extracolsep{\fill}}lrr@{}}
      \toprule
      \textbf{Method}
        & \textbf{SR}$\uparrow$
        & \textbf{SPL}$\uparrow$\\
      \midrule
      DAgRL\methodref{yokoyama2024hm3dovon} & 13.0 & 4.43\\
      Nav-R2\methodref{xiang2025navr2} & 16.0 & 8.10\\
      VLFM\methodref{yokoyama2024vlfm} & 21.0 & 11.44\\
      Uni-NaVid\methodref{zhang2025uninavid} & 30.0 & 16.41\\
      LightNav-0\methodref{wang2026lightnav} & 49.0 & 26.09\\
      StopWatch\methodref{liu2026stopwatch} & 56.0 & 28.47\\
      \midrule
      \textbf{NavRelay} & \textbf{68.0} & \textbf{36.23}\\
      \bottomrule
    \end{tabular*}
  \end{minipage}\hfill%
  \begin{minipage}[t]{0.48\linewidth}
    \centering
    \textbf{(b) HM3D-OVON} (Uni-LaViRA-100 )\par\smallskip
    \begin{tabular*}{\linewidth}
      {@{\extracolsep{\fill}}lrr@{}}
      \toprule
      \textbf{Method}
        & \textbf{SR}$\uparrow$
        & \textbf{SPL}$\uparrow$\\
      \midrule
      MTU3D\methodref{zhu2025mtu3d} & 40.7 & 14.2\\
      OmniNav\methodref{xue2026omninav} & 42.0 & 29.81\\
      LightNav-0\methodref{wang2026lightnav} & 44.0 & 18.07\\
      HarnessVLN\methodref{chen2026harnessvln} & 58.0 & 34.48\\
      StopWatch\methodref{liu2026stopwatch} & 59.0 & 31.77\\
      Uni-LaViRA\methodref{ding2026unilavira} & 60.0 & 40.5\\
      \midrule
      \textbf{NavRelay} & \textbf{64.0} & \textbf{50.01}\\
      \bottomrule
    \end{tabular*}
  \end{minipage}
  \par\smallskip
  {\scriptsize\raggedright
  All methods are evaluated on randomly sampled
100-episode subsets, with results averaged over
multiple runs where applicable.}
\end{table}

\subsubsection{Embodied Visual Tracking on EVT-Bench}

We evaluate NavRelay on EVT-Bench under single-target
tracking (STT) and distracted tracking (DT) settings.
Target identity references and temporal memory support
continuous following and target reacquisition.

As shown in Table~\ref{tab:evt}, NavRelay achieves
91.0\% SR, 90.59\% TR, and a tied-lowest CR of 1.0\%
in STT. In DT, NavRelay achieves the highest reported
SR (88.0\%) and TR (86.10\%) among the compared methods,
with a tied-lowest CR of 4.0\%. Compared with LightNav-0,
NavRelay improves DT-SR and DT-TR by 2.0 and 4.19
percentage points, respectively. Notably, the STT-to-DT
SR gap is only 3.0 percentage points for NavRelay,
compared with 7.0 for LightNav-0 and 25.0 for ReferTrack.
These results highlight NavRelay's following robustness
in the presence of distractors.

\begin{table}[!htb]
  \PaperTableStyle[\normalsize]
  \caption{Embodied visual tracking performance under STT
and DT on EVT-Bench, using 100 fixed episodes per setting.}
  \label{tab:evt}
  \setlength{\tabcolsep}{4pt}
  \begin{tabular*}{\linewidth}
    {@{\extracolsep{\fill}}lrrrrrr@{}}
    \toprule
    & \multicolumn{3}{c}{\textbf{STT}}
    & \multicolumn{3}{c}{\textbf{DT}}\\
    \cmidrule(lr){2-4}
    \cmidrule(lr){5-7}
    \textbf{Method}
      & \textbf{SR}$\uparrow$
      & \textbf{TR}$\uparrow$
      & \textbf{CR}$\downarrow$
      & \textbf{SR}$\uparrow$
      & \textbf{TR}$\uparrow$
      & \textbf{CR}$\downarrow$\\
    \midrule
    Uni-NaVid\methodref{zhang2025uninavid}
      & 59.0 & 62.41 & 12.0 & 45.0& 53.68 & 21.0\\
    ReferTrack\methodref{ye2026refertrack}
      & 89.0 & \textbf{91.17} & \textbf{1.0} & 64.0 & 75.14 & 15.0\\
    LightNav-0\methodref{wang2026lightnav}
      & \textbf{93.0} & 90.89 & 2.0 & 86.0 & 81.91 & \textbf{4.0}\\
    \midrule
    \textbf{NavRelay}
      & 91.0 & 90.59 & \textbf{1.0} & \textbf{88.0} & \textbf{86.1} & \textbf{4.0}\\
    \bottomrule
  \end{tabular*}
\end{table}

\subsection{Real-World Deployment}
\label{sec:real-world}

We deploy NavRelay on an AGIBOT D2 Max quadruped robot
to evaluate individual skill execution and compositional
navigation in real-world indoor environments.
The system uses a forward-facing RGB camera for visual
perception and semantic reasoning, together with LiDAR-based
mapping to maintain spatial memory during execution.
Fig.~\ref{fig:real-world-navigation}(a)--(c) illustrates
object navigation, instruction following, and human
following, with first-person observations and corresponding
spatial maps or following waypoints.

In the compositional task shown in
Fig.~\ref{fig:real-world-navigation}(d), the robot follows
the designated person and assesses the instructed
exit-and-turn condition before switching to route
navigation. The shared spatial map and execution history
are retained across skill handoffs, supporting subsequent
corridor navigation and object search.
These qualitative results demonstrate the practical
feasibility of completion-conditioned skill handoffs
and cross-skill state inheritance on a physical robot.

\noindent\begin{minipage}{\linewidth}
  \centering
  \includegraphics[width=\linewidth]{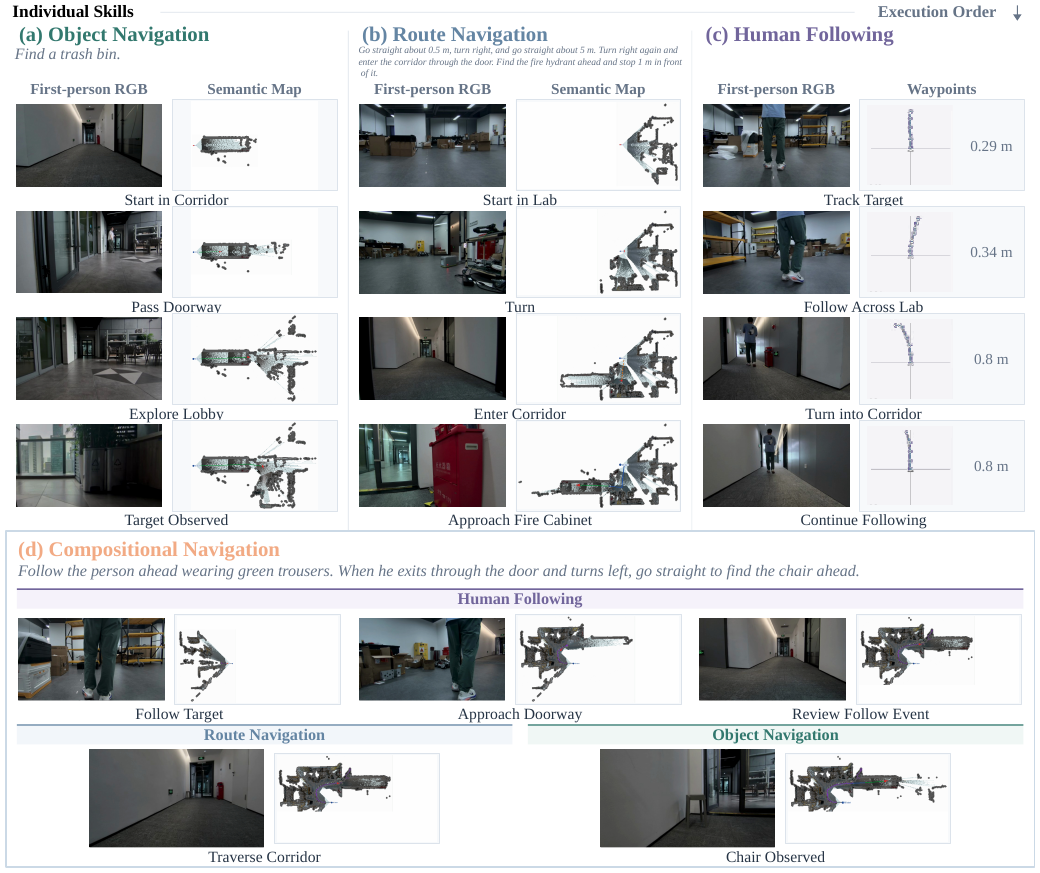}
  \captionof{figure}{\textbf{Real-world deployment of NavRelay.}
  (a)--(c) Individual skill execution for object navigation,
  route navigation, and human following, presented in
  top-to-bottom temporal order. First-person observations
  are paired with corresponding semantic maps or 
  waypoints.
  (d) Compositional navigation through event-conditioned
  skill handoffs among human following, route navigation,
  and object search, with shared spatial memory retained
  across stages. The final observation shows the target chair.}
  \label{fig:real-world-navigation}
\end{minipage}

\section{Conclusion}
\label{sec:conclusion}

We presented \textbf{NavRelay}, an embodied agent framework
for compositional navigation centered on progress-aware
coordination and cross-skill memory. By integrating PASS,
Cross-Skill Shared Execution Memory, and SCEP, NavRelay
decouples continuous skill execution from language-conditioned
stage advancement while preserving task state across handoffs.
On OmniNavBench, NavRelay achieves 61.0\% SR and 23.0\% CSR.
Progressive ablations highlight the complementary roles of
the proposed mechanisms, while stage-wise execution analysis
demonstrates improved ordered intermediate task completion
and goal-valid, order-consistent termination.
Evaluations on five additional navigation benchmarks and
real-world robot trials further demonstrate individual skill
competence and practical deployment feasibility.
These findings underscore the importance of grounding skill
handoffs in language-specified completion conditions and
actual execution progress for reliable compositional navigation.

\clearpage
\begingroup
\raggedright

\endgroup
\end{document}